%% file: final.tex
\documentclass[sigconf]{acmart}

\usepackage{amsfonts}

\usepackage{amssymb}
\usepackage{amsthm}
\usepackage{nicefrac}
\usepackage{algorithm}
\usepackage{algorithmic}
\usepackage{colortbl}
\usepackage{multirow}
\usepackage{enumitem}
\usepackage{pifont}

\usepackage{stfloats}
\usepackage{float}
\usepackage{tikz}
\usetikzlibrary{positioning,arrows.meta,decorations.pathreplacing}
\newcommand{\cmark}{\ding{51}}
\newcommand{\xmark}{\ding{55}}
\newcommand{\best}[1]{\textbf{#1}}
\newcommand{\second}[1]{\underline{#1}}
\newcommand{\ours}[1]{\cellcolor{blue!8}{#1}}
\newcommand{\nglora}{\textsc{NG-LoRA}}
\newcommand{\reals}{\mathbb{R}}
\newcommand{\E}{\mathbb{E}}
\newcommand{\calL}{\mathcal{L}}
\newcommand{\calD}{\mathcal{D}}

\copyrightyear{2027}
\acmYear{2027}
\setcopyright{cc}
\setcctype{by}
\acmConference[KDD '27]{Proceedings of the 33rd ACM SIGKDD Conference on Knowledge Discovery and Data Mining V.1}{August 01--05, 2027}{San Jose, CA, USA}
\acmBooktitle{Proceedings of the 33rd ACM SIGKDD Conference on Knowledge Discovery and Data Mining V.1 (KDD '27), August 01--05, 2027, San Jose, CA, USA}
\acmDOI{10.1145/3862868.3871344}
\acmISBN{979-8-4007-3134-1/2027/08}
\begin{document}

\title{NG-LoRA: Closed-Form Natural-Gradient Low-Rank Adaptation for Large Language Models}

\author{Yan Wen}
\orcid{0000-0001-5273-6456}
\affiliation{%
  \institution{University of Southern California}
  \city{Los Angeles}
  \state{CA}
  \country{USA}
}
\email{ywen8094@usc.edu}

\author{Zhaolu Kang}
\orcid{0009-0000-1163-1615}
\affiliation{%
  \institution{Peking University}
  \city{Beijing}
  \country{China}
}
\email{zlkang25@stu.pku.edu.cn}

\author{Siheng Wang}
\orcid{0009-0000-8499-5217}
\affiliation{%
  \institution{Westlake University}
  \city{Hangzhou}
  \country{China}
}
\email{wangsiheng@westlake.edu.cn}

\author{Shenghao Fu}
\orcid{0009-0009-0454-3460}
\affiliation{%
  \institution{University of Pennsylvania}
  \city{Philadelphia}
  \state{PA}
  \country{USA}
}
\email{shenghaf@engineering.upenn.edu}

\author{Guang Yang}
\orcid{0009-0005-2357-743X}
\affiliation{%
  \institution{Stevens Institute of Technology}
  \city{Hoboken}
  \state{NJ}
  \country{USA}
}
\email{yangguang0528@gmail.com}

\author{Chenhao Wei}
\orcid{0000-0002-2707-120X}
\affiliation{%
  \institution{Stevens Institute of Technology}
  \city{Hoboken}
  \state{NJ}
  \country{USA}
}
\email{wchweichenhao@gmail.com}

\author{Lingyu Jiang}
\orcid{0009-0009-1044-9323}
\affiliation{%
  \institution{Westlake University}
  \city{Hangzhou}
  \country{China}
}
\email{lingyu.jiang23@student.xjtlu.edu.cn}

\author{Zhengtao Yao}
\authornote{Corresponding author.}
\orcid{0009-0004-9790-5275}
\affiliation{%
  \institution{University of Southern California}
  \city{Los Angeles}
  \state{CA}
  \country{USA}
}
\email{zhengtaoyao@acm.org}

\renewcommand{\shortauthors}{Yan Wen et al.}

\begin{abstract}
Low-rank adaptation (LoRA) and its variants have become the dominant paradigm for parameter-efficient fine-tuning (PEFT) of large language models.
Existing data-aware initialization methods typically rely on a single signal---the pretrained weights, activation covariance, or gradient---when choosing the starting point for adapter optimization.
We introduce \nglora{}, which obtains the adapter factors by solving a rank-constrained natural-gradient objective in closed form and then trains them under the same budget as conventional adapters.
Our method estimates Kronecker-factored curvature (K-FAC) from a single forward-backward pass over a small calibration set, computes the unconstrained natural-gradient step, and projects it onto the best rank-$r$ approximation in the curvature-weighted norm using the Eckart--Young--Mirsky theorem.
For fixed, damped layer-wise K-FAC factors, the resulting update is the exact rank-$r$ minimizer of this quadratic surrogate; a per-layer trust-region rescaling is then applied as a stability safeguard, and the factors are injected into an unmodified LoRA module.
Across 7 benchmarks and 3 model backbones, with six baselines on every backbone (eleven on Qwen2.5-7B), \nglora{} and its DoRA variant rank first and second in average accuracy under a matched 1000-step budget, and \nglora{} stays ahead when baselines are independently tuned or given an equal wall-clock budget that includes its one-time construction cost. After construction, it retains LoRA's training throughput and memory footprint.
The gains emerge early: with 100 polish steps, \nglora{} is within $1.1$ points of its best GSM8K result across all evaluated budgets.
With zero post-construction optimizer steps, the closed-form adapter is the strongest constructed initialization on Qwen2.5-7B and Llama-3.1-8B, and on Qwen2.5-7B it matches the average accuracy of a fully trained LoRA.
\end{abstract}

\ccsdesc[500]{Computing methodologies~Machine learning}
\ccsdesc[500]{Computing methodologies~Natural language processing}
\ccsdesc[300]{Computing methodologies~Neural networks}
\ccsdesc[100]{Theory of computation~Mathematical optimization}

\keywords{parameter-efficient fine-tuning, low-rank adaptation, natural
  gradient, Kronecker-factored curvature, second-order optimization,
  large language models}

\maketitle

\input{introduction}
\input{related_work}
\input{method}
\input{experiments}
\input{conclusion}


\label{endofbody}

\bibliographystyle{ACM-Reference-Format}
\bibliography{references}

\appendix
\input{appendix}

\end{document}

%% file: introduction.tex
\section{Introduction}
\label{sec:intro}

Large language models~\citep{dubey2024llama3,qwen2024qwen25,jiang2023mistral} increasingly support multiple workloads within a single deployment, from general instruction following to specialized code generation~\citep{niu2026cme} and memory-augmented GUI agents~\citep{zhang2026action}, each with distinct accuracy requirements.
Fully fine-tuning a separate model for every workload is often impractical because it requires storing a complete set of model parameters for each one, and inference-side compression such as variable-rate visual token coding~\citep{zhang2026query} does not reduce this storage.
Practitioners therefore rely on parameter-efficient fine-tuning, for which Low-Rank Adaptation (LoRA)~\citep{hu2022lora} has become a standard choice.
LoRA augments a frozen projection $W$ such that the layer computes $y = (W + B A_\text{lora})\,x$, where the adapter rank $r$ is much smaller than either dimension; this design is motivated by the low intrinsic dimension of fine-tuning updates~\citep{aghajanyan2021intrinsic}.
Because $B$ is initialized to zero, the adapted model initially reproduces the base model, and the adapter is learned entirely through gradient-based training.

Under a fixed training budget, an adapter's final performance can depend strongly on its starting point.
Prior work improves this starting point using partial information: the pretrained weights alone~\citep{meng2024pissa}, the activation covariance~\citep{paischer2025eva}, or the fine-tuning gradient~\citep{wang2024lora_ga}.
\citet{zhang2025loraone}, for example, uses the top-$r$ singular subspace of a single full fine-tuning gradient.
Other methods instead modify the optimization trajectory~\citep{hayou2024loraplus,liu2024dora,wang2025lorapro}.
None jointly uses the activation covariance, output-gradient covariance, and gradient---the information needed to derive the optimal rank-$r$ update under a K-FAC quadratic surrogate.

This joint objective admits a closed-form solution.
Whereas the ordinary gradient treats all parameter directions in the same Euclidean geometry, the natural gradient weights directions according to their effect on the model's predictive distribution; under a local quadratic loss model, it gives the layerwise optimum.
Approximating the Fisher information~\citep{martens2015optimizing} as the Kronecker product of an activation covariance $A$ and an output-gradient covariance $G$ makes the step computable as $-G^{-1}\,\nabla_W \calL\,A^{-1}$.
Using this step directly for adapter construction, however, introduces a numerical challenge.
In the models we study, the eigenvalues of $G$ are on the order of $10^{-7}$, approximately seven orders of magnitude smaller than those of $A$; the smallest eigenvalues are therefore dominated by estimation noise, and directly inverting $G$ degrades rather than adapts the model (Section~\ref{sec:stabilization}).

We introduce \nglora{} (Natural Gradient LoRA), which constructs adapter factors in closed form rather than initializing them randomly (Figure~\ref{fig:pipeline}).
A single forward-backward pass over a small calibration set accumulates $A$, $G$, and the layer gradient.
We then trace-normalize, damp, and eigenvalue-clamp the covariance factors to correct the scale mismatch.
After whitening by both factors, a truncated SVD yields the rank-$r$ update closest to the unconstrained step \emph{in the curvature-weighted norm}, as established by the Eckart--Young--Mirsky theorem (Theorem~\ref{thm:main}).
The resulting factors can be inserted into an unmodified LoRA module.
Applying the same construction to the magnitude--direction parameterization of DoRA~\citep{liu2024dora} yields a second variant, NG-DoRA.
Unlike prior one-step methods, which truncate in the Frobenius norm and thus retain directions that are largest in parameter space, our $G \otimes A$ weighting measures approximation error in units of the quadratic loss surrogate and retains the directions that contribute most to the predicted loss reduction.

Under the 1000-step budget used by all methods, \nglora{} and its DoRA variant match or outperform the six baselines evaluated on all three backbones.
\nglora{} exceeds the strongest baseline by $2.4$ points in the cross-backbone average, while rank $r{=}4$ performs within half a point of the best rank.
In an exploratory zero-step evaluation on Qwen2.5-7B, the constructed adapter also matches a fully trained LoRA without any gradient updates ($56.5$ versus $56.3$).

Our contributions are the following.
\begin{enumerate}[leftmargin=1.4em,itemsep=2pt]
    \item \textbf{Closed-form adapter construction.} We derive rank-$r$ LoRA factors that minimize a K-FAC quadratic surrogate and show that the rank-constrained solution is obtained by projection in the curvature-weighted norm rather than the Frobenius norm (Section~\ref{sec:method}).

    \item \textbf{Numerical stabilization at scale.} We attribute the failure of naive K-FAC inversion at the 7B scale to the extremely small magnitude of the gradient covariance and introduce a trace-normalization, damping, and eigenvalue-clamping scheme that stabilizes the computation (Section~\ref{sec:stabilization}).

    \item \textbf{Strong performance under a fixed budget.} Under the standard 1000-step budget, \nglora{} and its DoRA variant rank first and second in average accuracy across 7 benchmarks and 3 backbones, with six baselines on every backbone (eleven on Qwen2.5-7B). We further show that the constructed adapter can be used without additional training on Qwen2.5-7B (Section~\ref{sec:experiments}).
\end{enumerate}

%% file: related_work.tex
\section{Related Work}
\label{sec:related}

The need to adapt increasingly large pretrained models without full fine-tuning has motivated extensive research on PEFT.
Early approaches include adapter layers~\citep{houlsby2019adapters}, which insert small bottleneck modules between transformer layers; prefix tuning~\citep{li2021prefix}, which learns continuous prefixes for the transformer activations; and prompt tuning~\citep{lester2021prompt}, which prepends learned soft tokens to the input.
LoRA~\citep{hu2022lora} learns additive low-rank weight updates and introduces no additional inference latency after the update is merged into the pretrained weights.
QLoRA~\citep{dettmers2023qlora} further reduces memory by storing the frozen base model in 4-bit NormalFloat while training LoRA adapters with higher-precision computation.
Knowledge distillation into compact students~\citep{li2025ammkd} and efficient decoupled architectures~\citep{wang2026deco} are complementary routes to efficiency, but they train a new model rather than adapting the pretrained one.

A first line of work seeks better starting points for adapter training.
PiSSA~\citep{meng2024pissa} initializes LoRA factors from the top singular vectors of the pretrained weight matrix $W$, and freezes the residual, so the adapter starts aligned with the principal subspace while the model output is unchanged.
EVA-LoRA~\citep{paischer2025eva} uses an SVD of the activation covariance to initialize $A$ along directions of high explained variance.
LoRA-GA~\citep{wang2024lora_ga} aligns initialization with the gradient direction $\nabla_W \calL$ via its SVD and subtracts the initial adapter from the frozen weight, leaving the model output unchanged.
LoRA-One~\citep{zhang2025loraone} initializes from the top-$r$ singular subspace of a single full fine-tuning gradient.
These methods can improve convergence, although the starting point alone does not determine the outcome of a fixed-budget optimization run.

A second line of work leaves the initialization alone and reshapes the parameterization or the optimizer instead.
LoRA+~\citep{hayou2024loraplus} demonstrates that the standard LoRA parameterization leads to suboptimal learning when $A$ and $B$ share the same learning rate, and proposes asymmetric rates with a ratio of $\eta_B / \eta_A \approx 16$.
DoRA~\citep{liu2024dora} decomposes each adapted weight into magnitude and direction components, inspired by weight normalization, achieving more stable training.
LoRA-Pro~\citep{wang2025lorapro} projects gradients of the low-rank matrices so that the resulting low-rank gradient better approximates the full fine-tuning gradient.
MoRA~\citep{jiang2024mora} replaces the low-rank bottleneck with a square matrix and non-parametric operators to enable high-rank updates while keeping the same parameter count.
VeRA~\citep{kopiczko2024vera} shares a single pair of random frozen low-rank matrices across all layers and trains only per-layer scaling vectors, reducing parameter count by orders of magnitude.
MELoRA~\citep{ren2024melora} trains a mini-ensemble of small LoRA modules to increase effective rank while reducing total parameters.
OrthAlign~\citep{lin2026orthalign} restricts the updates for different alignment objectives to orthogonal subspaces so that they do not interfere.
These approaches modify the adapter parameterization or optimization trajectory but do not use the local loss geometry to choose the initial update.

Separate from these PEFT methods, the natural gradient~\citep{amari1998natural} preconditions parameter updates with the inverse Fisher information matrix, yielding updates invariant to model reparameterization.
Direct computation of the Fisher is intractable for large models, leading to practical approximations.
K-FAC~\citep{martens2015optimizing,grosse2016kronecker} approximates the Fisher as a Kronecker product of two smaller matrices---the activation covariance $A = \E[xx^\top]$ and output-gradient covariance $G = \E[gg^\top]$---making inversion efficient.
EKFAC~\citep{george2018fast} further diagonalizes within the Kronecker eigenbasis.
Whereas K-FAC has primarily served as an \emph{optimizer} for neural-network training, we use it to \emph{construct} adapters in closed form: we compute the natural gradient, project it to low rank in the curvature-weighted norm, and inject the result directly as LoRA factors.

Prior data-aware methods derive their starting point from a single source and subsequently train the adapter, whereas other methods modify the parameterization or optimizer (LoRA+, DoRA, LoRA-Pro, MoRA, VeRA, and MELoRA).
In contrast, \nglora{} constructs the adapter from the natural gradient under the Kronecker-factored curvature $G \otimes A$.
Under an equal training budget, this construction yields the highest average accuracy among the evaluated methods; on Qwen2.5-7B, it is also competitive with a fully trained LoRA before any additional training.
The closest work is LoRA-One~\citep{zhang2025loraone}, which likewise computes a closed-form step from a single gradient but uses the unpreconditioned gradient and truncates it in the Frobenius norm.
\nglora{} instead whitens the step by both K-FAC factors and projects it in the curvature-weighted norm (Theorem~\ref{thm:main}).
Table~\ref{tab:taxonomy} summarizes these distinctions.

\begin{table}[t]
\centering
\caption{\textbf{Taxonomy of LoRA variants.} Only NG methods use both K-FAC curvature factors.}
\label{tab:taxonomy}
\setlength{\tabcolsep}{3pt}
\begin{tabular}{@{}>{\raggedright\arraybackslash}p{0.40\columnwidth}
                    >{\raggedright\arraybackslash}p{0.19\columnwidth}cc@{}}
\toprule
\textbf{Method(s)} & \textbf{Signal} & \textbf{Train} & \textbf{Curv.} \\
\midrule
Random/reparam.\ (6) & Random & \cmark & \xmark \\
PiSSA & Weight SVD & \cmark & \xmark \\
EVA-LoRA & Act.\ cov. & \cmark & $A$ only \\
LoRA-GA / LoRA-One & Grad.\ SVD & \cmark & \xmark \\
LoRA-Pro & Grad.\ proj. & \cmark & \xmark \\
\midrule
\textbf{NG-LoRA / NG-DoRA} & K-FAC & Opt. & \textbf{$G \otimes A$} \\
\bottomrule
\end{tabular}
\end{table}

%% file: method.tex
\section{Method}
\label{sec:method}

\begin{figure*}[t]
\centering
\small
\includegraphics[width=\textwidth]{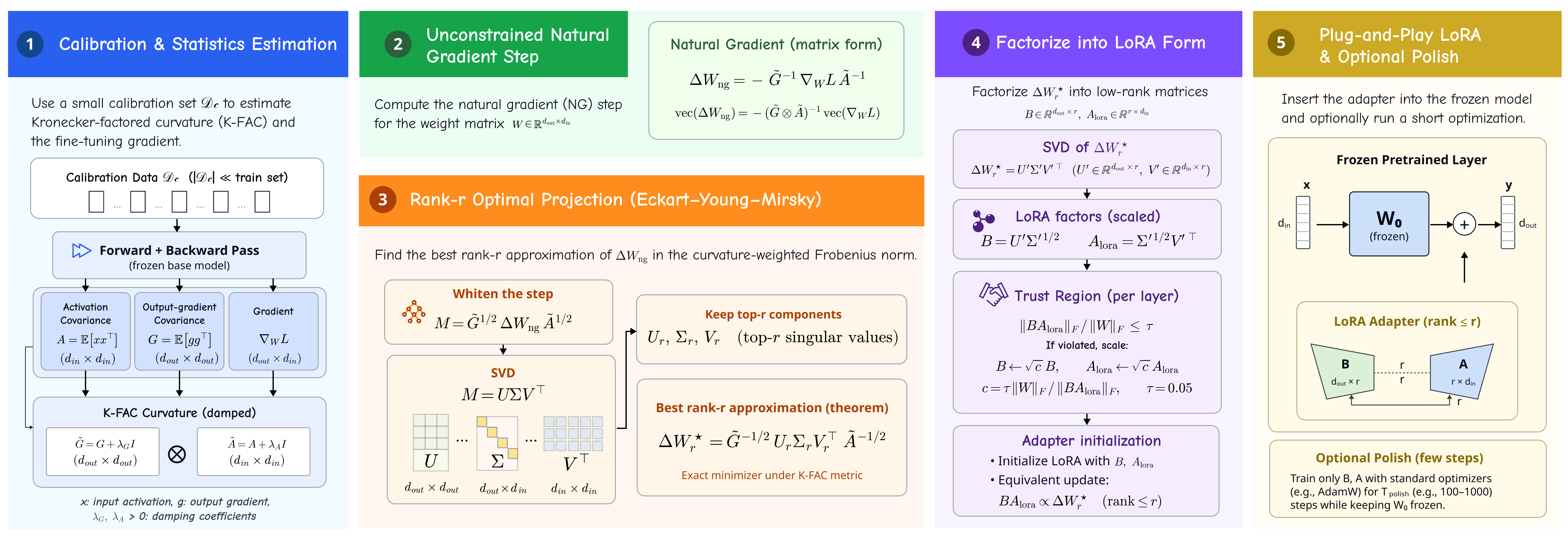}
\caption{\textbf{Overview of \nglora{}.}
From one calibration forward-backward pass, \nglora{} estimates the layer gradient and regularized K-FAC factors (1), computes the natural-gradient step (2), and obtains its curvature-weighted rank-$r$ projection by whitening, truncated SVD, and unwhitening (3). A second SVD forms balanced LoRA factors, followed by trust-region rescaling (4); the adapter is then injected and optionally polished (5).}
\label{fig:pipeline}
\Description{A five-stage diagram of NG-LoRA. Stage one runs a forward-backward
pass through a frozen pretrained layer on a small calibration set and estimates
the activation covariance, output-gradient covariance, and weight gradient;
trace normalization, damping, and eigenvalue clamping regularize the two K-FAC
factors. Stage two computes the unconstrained natural-gradient update. Stage
three whitens that update, keeps the top-r singular components, and unwhitens
the result to obtain the exact rank-r optimum of the damped projection under
the curvature-weighted metric. Stage four factorizes the rank-r update into
balanced LoRA matrices, applies the per-layer trust-region cap when needed, and
initializes the adapter. Stage five inserts the adapter into the frozen model
and optionally refines it with the standard LoRA training loop.}
\end{figure*}

We present \nglora{}, a method that \emph{constructs} low-rank adapters in closed form from Kronecker-factored natural-gradient information rather than \emph{initializing} them randomly.
The central observation is that finding the optimal rank-$r$ LoRA update under a quadratic surrogate reduces to a curvature-weighted low-rank approximation problem with an exact solution given by the Eckart--Young--Mirsky theorem.
Figure~\ref{fig:pipeline} illustrates the full \nglora{} pipeline.
We derive the natural-gradient objective under a K-FAC surrogate (\S\ref{sec:objective}--\ref{sec:kfac}), obtain the closed-form rank-constrained solution and its induced factorization (\S\ref{sec:rank_constrained}--\ref{sec:factor_projection}), and describe the numerical stabilization required at the 7B scale (\S\ref{sec:stabilization}).

\subsection{Preliminaries: Low-Rank Adaptation}
\label{sec:lora_background}

Consider a pretrained transformer with $L$ linear projections.
Each layer $l$ computes $y = W_l x$ from a frozen weight matrix $W_l \in \reals^{d_\text{out} \times d_\text{in}}$ and input activation $x \in \reals^{d_\text{in}}$.
Low-Rank Adaptation (LoRA)~\citep{hu2022lora} augments each target layer with a low-rank update:
\begin{equation}
y = (W + \Delta W)\,x = W x + B A_\text{lora}\, x,
\label{eq:lora}
\end{equation}
where $B \in \reals^{d_\text{out} \times r}$ and $A_\text{lora} \in \reals^{r \times d_\text{in}}$ are trainable adapter matrices, and $r \ll \min(d_\text{in}, d_\text{out})$ denotes the adapter rank.
In standard LoRA, $B$ is initialized to zero and $A_\text{lora}$ to a random Gaussian, and both are trained by gradient descent on the downstream task.
A scaling factor $\alpha / r$ modulates the update magnitude; we set $\alpha = r$ throughout (\S\ref{sec:factor_projection}), so the ratio is $1$.
\nglora{} instead computes $B$ and $A_\text{lora}$ directly and uses them as the starting point for training.

\subsection{Natural Gradient Objective}
\label{sec:objective}

We formulate adapter construction as a \emph{per-layer optimization problem}.
For a layer with weight $W$ and downstream loss $\calL$, we seek the rank-constrained update $\Delta W = B A_\text{lora}$ that minimizes a local approximation to the loss.
A second-order Taylor expansion around the pretrained weights yields the quadratic surrogate
\begin{equation}
\begin{aligned}
\calL(W + \Delta W) &\approx \calL(W) + \left\langle \nabla_W \calL,\; \Delta W \right\rangle \\
&\quad + \frac{1}{2}\,\mathrm{vec}(\Delta W)^\top F\,\mathrm{vec}(\Delta W),
\end{aligned}
\label{eq:quadratic}
\end{equation}
where $\langle \cdot, \cdot \rangle$ denotes the matrix inner product (the trace of $(\cdot)^\top (\cdot)$), and $F$ is the empirical Fisher information matrix:
\begin{equation}
F = \E_{(x,y) \sim p_\text{data}}\!\left[\mathrm{vec}\!\left(\frac{\partial \ell}{\partial W}\right)\mathrm{vec}\!\left(\frac{\partial \ell}{\partial W}\right)^{\!\top}\right] \in \reals^{d_\text{out} d_\text{in} \times d_\text{out} d_\text{in}},
\label{eq:fisher}
\end{equation}
Here, $\ell$ denotes the per-sample loss, and $\mathrm{vec}(\cdot)$ denotes the row-stacking vectorization used throughout.
Under this convention, the Kronecker factorization below is $G \otimes A$; under column stacking, it would be $A \otimes G$.
Minimizing the surrogate~\eqref{eq:quadratic} without any rank constraint gives the classical \emph{natural gradient} update~\citep{amari1998natural}:
\begin{equation}
\mathrm{vec}(\Delta W_\text{ng}) = -F^{-1}\,\mathrm{vec}(\nabla_W \calL),
\label{eq:nat_grad_full}
\end{equation}
This update follows the steepest-descent direction in the space of predictive distributions rather than in Euclidean parameter space.
Under the exact Fisher, the natural gradient is invariant to reparameterization and can converge faster than the ordinary gradient~\citep{amari1998natural,martens2020new}.
We instead use the empirical Fisher as a tractable surrogate~\citep{kunstner2019limitations}: it can be assembled from gradients already produced by the backward pass, whereas the exact Fisher would require sampling labels from the model's predictive distribution.
Directly computing and inverting $F \in \reals^{d_\text{out} d_\text{in} \times d_\text{out} d_\text{in}}$ nevertheless remains intractable for modern LLMs.
For a single layer with $d_\text{in} = d_\text{out} = 4096$, $F$ would contain ${\sim}2.8 \times 10^{14}$ entries.

\subsection{Kronecker-Factored Curvature Approximation}
\label{sec:kfac}

To make the natural gradient tractable, we adopt the Kronecker-Factored Approximate Curvature (K-FAC) framework~\citep{martens2015optimizing,grosse2016kronecker}.
For a linear layer computing $y = Wx$, K-FAC approximates the Fisher as a Kronecker product of two much smaller matrices:
\begin{equation}
F \;\approx\; G \otimes A,
\label{eq:kfac}
\end{equation}
where the \emph{activation covariance} and \emph{output-gradient covariance} are defined as
\begin{align}
A &= \E\!\left[x\, x^\top\right] \in \reals^{d_\text{in} \times d_\text{in}}, \label{eq:cov_A} \\
G &= \E\!\left[g\, g^\top\right] \in \reals^{d_\text{out} \times d_\text{out}}, \label{eq:cov_G}
\end{align}
where $g = \partial \ell / \partial y \in \reals^{d_\text{out}}$ is the gradient of the per-sample loss with respect to the layer's pre-activation output.
This factorization reduces storage from $O(d_\text{in}^2 d_\text{out}^2)$ to $O(d_\text{in}^2 + d_\text{out}^2)$ and enables efficient inversion through the identity $(G \otimes A)^{-1} = G^{-1} \otimes A^{-1}$.
The factorization is exact when a layer's input activations and output gradients are statistically independent.
As in prior work~\citep{martens2015optimizing,grosse2016kronecker}, we otherwise treat it as an approximation and assess its utility empirically.
Because K-FAC is applied independently to each layer, the resulting curvature model contains no cross-layer terms.

With this factorization, the unconstrained natural gradient~\eqref{eq:nat_grad_full} simplifies to a compact matrix expression:
\begin{equation}
\Delta W_\text{ng} = -G^{-1}\,\nabla_W \calL\, A^{-1},
\label{eq:nat_grad}
\end{equation}
This expression requires only two matrix inversions, of sizes $d_\text{out} \times d_\text{out}$ and $d_\text{in} \times d_\text{in}$, rather than one inversion of size $d_\text{out} d_\text{in} \times d_\text{out} d_\text{in}$.

\paragraph{Efficient covariance collection.}
We register forward and backward hooks on every target linear layer.
During a single forward-backward pass over $N$ calibration samples, the hooks accumulate three sufficient statistics for each layer:
\begin{equation}
\begin{aligned}
A &\leftarrow \frac{1}{N_\text{tok}} \sum_{t=1}^{N_\text{tok}} x_t\, x_t^\top, \\
G &\leftarrow \frac{1}{N_\text{tok}} \sum_{t=1}^{N_\text{tok}} g_t\, g_t^\top, \\
\nabla_W \calL &\leftarrow \frac{1}{N_\text{tok}} \sum_{t=1}^{N_\text{tok}} g_t\, x_t^\top,
\end{aligned}
\label{eq:collection}
\end{equation}
where $t$ indexes all tokens in the calibration set and $N_\text{tok}$ is their total number.
We use $N{=}256$ samples from the Alpaca~\citep{taori2023alpaca} training distribution.
The forward hook captures the input activation $x_t$, and the backward hook captures the output gradient $g_t$; both are flattened over the batch and sequence dimensions before the outer products are accumulated.

\subsection{Rank-Constrained Optimal Projection}
\label{sec:rank_constrained}

The natural-gradient update $\Delta W_\text{ng}$ is generally a full-rank $d_\text{out} \times d_\text{in}$ matrix and therefore cannot be used directly as a LoRA adapter.
We project it to rank $r$ while preserving as much curvature-weighted information as possible.
The projection is performed \emph{in the curvature-weighted norm} rather than the Frobenius norm because directions assigned high curvature by the Fisher have a larger effect on the model's predictive distribution.

\begin{definition}[Curvature-weighted norm]
\label{def:curv_norm}
Given the K-FAC factorization $F \approx G \otimes A$, the curvature-weighted norm of a weight perturbation $\Delta W$ is
\begin{equation}
\begin{aligned}
\|\Delta W\|_{G \otimes A}^2 &\;\triangleq\; \mathrm{vec}(\Delta W)^\top (G \otimes A)\,\mathrm{vec}(\Delta W) \\
&= \left\|G^{1/2}\,\Delta W\, A^{1/2}\right\|_F^2,
\end{aligned}
\label{eq:curv_norm}
\end{equation}
Here, $\|\cdot\|_F$ is the ordinary Frobenius norm.
The second equality follows from the row-stacking identity $\mathrm{vec}(G^{1/2} \Delta W A^{1/2}) = (G^{1/2} \otimes A^{1/2})\,\mathrm{vec}(\Delta W)$, which holds because $A^{1/2}$ is symmetric.
Damping (\S\ref{sec:stabilization}) ensures that $G, A \succ 0$, so both the square roots $G^{1/2}, A^{1/2}$ and the inverse square roots used below are well defined.
\end{definition}

This projection is not an additional heuristic; it is the rank-constrained minimizer of the surrogate itself.
Completing the square in~\eqref{eq:quadratic} and using $(G \otimes A)\,\mathrm{vec}(\Delta W_\text{ng}) = -\mathrm{vec}(\nabla_W \calL)$ gives
$\langle \nabla_W \calL, \Delta W\rangle + \tfrac{1}{2}\|\Delta W\|_{G \otimes A}^2 = \tfrac{1}{2}\|\Delta W - \Delta W_\text{ng}\|_{G \otimes A}^2 + \text{const}$,
so minimizing the surrogate subject to $\mathrm{rank}(\Delta W) \leq r$ is equivalent to finding the rank-$r$ update closest to $\Delta W_\text{ng}$ in the curvature-weighted norm:
\begin{equation}
\Delta W^\star_r = \arg\min_{\mathrm{rank}(\Delta W) \leq r}\; \left\|G^{1/2}\!\left(\Delta W - \Delta W_\mathrm{ng}\right) A^{1/2}\right\|_F^2.
\label{eq:rank_obj}
\end{equation}

\begin{theorem}[Optimal Low-Rank Natural Gradient Adapter]
\label{thm:main}
The solution to~\eqref{eq:rank_obj} is given by the following three-step procedure:
\begin{enumerate}[leftmargin=2em]
    \item \textbf{Whiten.}\; Transform the natural gradient into the isotropic curvature space:
    \begin{equation}
    M = G^{1/2}\,\Delta W_\mathrm{ng}\, A^{1/2} \in \reals^{d_\text{out} \times d_\text{in}}.
    \label{eq:whiten}
    \end{equation}
    \item \textbf{Truncated SVD.}\; Compute the rank-$r$ truncated SVD of $M$:
    \begin{equation}
    \begin{aligned}
    M &\approx U_r \Sigma_r V_r^\top, \\
    U_r &\in \reals^{d_\text{out} \times r},\; \Sigma_r = \mathrm{diag}(\sigma_1, \ldots, \sigma_r),\; V_r \in \reals^{d_\text{in} \times r},
    \end{aligned}
    \label{eq:trunc_svd}
    \end{equation}
    retaining only the top-$r$ singular triplets ordered by $\sigma_1 \geq \sigma_2 \geq \cdots \geq \sigma_r > 0$ (assuming $\mathrm{rank}(M) \geq r$; the minimizer is unique when $\sigma_r > \sigma_{r+1}$).
    \item \textbf{Unwhiten.}\; Map back to the original parameter space:
    \begin{equation}
    \Delta W^\star_r = G^{-1/2}\, U_r\, \Sigma_r\, V_r^\top\, A^{-1/2}.
    \label{eq:unwhiten}
    \end{equation}
\end{enumerate}
\end{theorem}

\begin{proof}
Substituting $\tilde{W} = G^{1/2}\,\Delta W\, A^{1/2}$ into~\eqref{eq:rank_obj} yields an equivalent problem in the whitened space:
\begin{equation}
\tilde{W}^\star = \arg\min_{\mathrm{rank}(\tilde{W}) \leq r}\; \left\|\tilde{W} - M\right\|_F^2.
\label{eq:whitened_obj}
\end{equation}
By the Eckart--Young--Mirsky theorem~\citep{eckart1936approximation,mirsky1960symmetric}, the best rank-$r$ Frobenius-norm approximation to any matrix $M$ is its rank-$r$ truncated SVD: $\tilde{W}^\star = U_r \Sigma_r V_r^\top$.
The approximation error equals $\sum_{i>r} \sigma_i^2$, where $\sigma_i$ are the singular values of $M$.
Reverting the change of variables via $\Delta W = G^{-1/2}\,\tilde{W}\, A^{-1/2}$ yields the stated result.
\end{proof}

\paragraph{Scope of the optimality claim.}
Theorem~\ref{thm:main} characterizes the exact optimum of the idealized objective~\eqref{eq:rank_obj}.
The implemented construction differs from this idealized objective in two controlled respects.
First, it solves the problem using the \emph{regularized} factors $\tilde{A}, \tilde{G}$ obtained after trace normalization, damping, and eigenvalue clamping (\S\ref{sec:stabilization}).
Second, it imposes the trust-region constraint~\eqref{eq:safeguard}.
The constructed adapter is therefore the exact rank-$r$ optimum of the \emph{damped} projection and is subsequently rescaled to satisfy the trust region.
This rescaling is a feasibility projection, not the solution to a joint rank- and norm-constrained problem.
Both departures are empirically beneficial, and removing the trust region degrades accuracy substantially.
These results suggest that the unregularized quadratic model does not accurately describe the loss surface at the scale of the full natural-gradient step.

\paragraph{Intuition.}
Substituting~\eqref{eq:nat_grad} into~\eqref{eq:whiten} gives $M = -G^{-1/2}\,\nabla_W \calL\,A^{-1/2}$.
The squared singular values of $M$ therefore quantify each direction's contribution to the predicted loss reduction under the quadratic surrogate.
The full step achieves $\tfrac{1}{2}\|\Delta W_\text{ng}\|_{G \otimes A}^2 = \tfrac{1}{2}\sum_i \sigma_i^2$, of which the rank-$r$ truncation retains the fraction
\begin{equation}
\rho_r = \frac{\sum_{i=1}^{r} \sigma_i^2}{\sum_{i=1}^{\min(d_\text{out},d_\text{in})} \sigma_i^2},
\label{eq:explained_var}
\end{equation}
We call $\rho_r$ the \emph{explained variance ratio} and monitor it as a diagnostic during construction.
Truncating $M$ therefore retains directions for which the natural-gradient step yields the largest predicted loss reduction---those with a large gradient relative to their curvature.
By contrast, applying the SVD to the raw gradient $\nabla_W \calL$ (as in LoRA-GA~\citep{wang2024lora_ga}) or the weight matrix itself (as in PiSSA~\citep{meng2024pissa}) ranks directions by their magnitude in parameter space rather than by their effect on the loss.

\subsection{LoRA Factor Extraction and Injection}
\label{sec:factor_projection}

For compatibility with the standard LoRA parameterization~\eqref{eq:lora}, the optimal rank-$r$ update $\Delta W^\star_r$ from Theorem~\ref{thm:main} must be expressed as $B A_\text{lora}$.
We refactor $\Delta W^\star_r$ using a second SVD, $\Delta W^\star_r = U' \Sigma' V'^\top$, and split its singular values \emph{symmetrically} between the two factors:
\begin{equation}
B = U'\, \Sigma'^{1/2} \;\in \reals^{d_\text{out} \times r},
\qquad
A_\text{lora} = \Sigma'^{1/2}\, V'^\top \;\in \reals^{r \times d_\text{in}},
\label{eq:factor_projection}
\end{equation}
so that $B\,A_\text{lora} = \Delta W^\star_r$ and, since $U'$ and $V'$ have orthonormal columns, $\|B\|_F = \|A_\text{lora}\|_F$ exactly.
This balance improves subsequent polish training empirically by avoiding a ``lazy regime'' in which one factor dominates.

\paragraph{PEFT module injection.}
When injecting the computed factors into the Hugging Face PEFT framework~\citep{hu2022lora}, we account for LoRA's internal scaling.
PEFT applies the update as $\Delta W x = (\alpha/r) \cdot B\,(A_\text{lora}\,x)$ with a user-specified $\alpha$.
We set $\alpha = r$ so that $\alpha/r = 1$, and directly write:
\begin{equation}
\texttt{lora\_A.weight} \leftarrow A_\text{lora}, \qquad \texttt{lora\_B.weight} \leftarrow B.
\label{eq:injection}
\end{equation}

\paragraph{Trust region.}
To prevent any layer from receiving a disproportionately large update, which can destabilize the model, we impose a maximum update-to-weight ratio $\tau$:
\begin{equation}
\begin{aligned}
&\text{if}\;\;\frac{\|B\,A_\text{lora}\|_F}{\|W\|_F} > \tau, \\
&\text{then}\;\; B \leftarrow B \cdot \sqrt{c},\;\; A_\text{lora} \leftarrow A_\text{lora} \cdot \sqrt{c}, \\
&\text{where}\;\; c = \frac{\tau \cdot \|W\|_F}{\|B\,A_\text{lora}\|_F}.
\end{aligned}
\label{eq:safeguard}
\end{equation}
We use $\tau = 0.05$ by default, capping each layer's adapter update at 5\% of the corresponding pretrained weight norm.
Because both factors are scaled by the same $\sqrt{c}$, this operation preserves both the rank-$r$ subspace and the balance $\|B\|_F = \|A_\text{lora}\|_F$.
Accuracy varies by at most $1.5$ points on GSM8K for $\tau$ between $0.02$ and $0.10$, so the same value is used for all three backbones.

\subsection{NG-DoRA Variant}
\label{sec:ng_dora}

DoRA~\citep{liu2024dora} decomposes each adapted weight into \emph{magnitude} and \emph{direction} components to improve training stability.
We extend our closed-form construction to this parameterization as follows.
Given the optimal rank-$r$ update $\Delta W^\star_r$, we first compute the adapted weight
\begin{equation}
W' = W + \Delta W^\star_r = W + B\,A_\text{lora}.
\label{eq:adapted_weight}
\end{equation}
The DoRA decomposition extracts a per-output-neuron magnitude vector and a normalized direction matrix:
\begin{align}
m_i &= \|W'_{i,:}\|_2 \;\;\in \reals, \quad i = 1, \ldots, d_\text{out}, \label{eq:dora_mag} \\
\hat{W}' &= \mathrm{diag}(m)^{-1}\, W' \;\;\in \reals^{d_\text{out} \times d_\text{in}}, \label{eq:dora_dir}
\end{align}
where $W'_{i,:}$ denotes the $i$-th row of $W'$.
The residual between the adapted and original normalized directions is
\begin{equation}
R = \hat{W}' - \hat{W}, \qquad \text{where}\;\; \hat{W}_{i,:} = W_{i,:}\,/\,\|W_{i,:}\|_2.
\label{eq:dir_residual}
\end{equation}
We then refactor $R$ into rank-$r$ form using the SVD $R \approx \hat{U}_r \hat{\Sigma}_r \hat{V}_r^\top$ and split the singular values symmetrically:
\begin{equation}
\hat{B} = \hat{U}_r\,\hat{\Sigma}_r^{1/2}, \qquad \hat{A}_\text{lora} = \hat{\Sigma}_r^{1/2}\,\hat{V}_r^\top.
\label{eq:dora_factors}
\end{equation}
We inject both the magnitude vector $m = (m_1, \ldots, m_{d_\text{out}})^\top$ and the directional factors $(\hat{B}, \hat{A}_\text{lora})$ into the PEFT DoRA module, preserving the magnitude--direction separation during subsequent optional polish training.

\subsection{Numerical Stabilization}
\label{sec:stabilization}

A naive application of the procedure in \S\ref{sec:rank_constrained} to billion-parameter LLMs fails because the covariance matrices $A$ and $G$ are severely ill-conditioned.
We use three stabilization techniques, each addressing a distinct numerical failure mode, together with an initial symmetrization safeguard.

\paragraph{Symmetrization (preliminary).}
Floating-point errors introduced while the forward and backward hooks accumulate statistics can make the empirical covariance estimates slightly asymmetric.
We enforce symmetry before any downstream computation:
\begin{equation}
A \leftarrow \tfrac{1}{2}(A + A^\top), \qquad G \leftarrow \tfrac{1}{2}(G + G^\top).
\label{eq:symmetrize}
\end{equation}

\paragraph{(i) Trace normalization.}
In the LLMs we study, the activation covariance $A$ typically has eigenvalues of order $O(1)$, whereas the output-gradient covariance $G$ has eigenvalues of order $O(10^{-7})$, reflecting the small gradients of well-trained models.
Naive inversion can therefore produce $G^{-1}$ entries of order $O(10^{7})$ and severely amplify covariance-estimation noise.
We normalize each matrix to unit average eigenvalue:
\begin{equation}
A \leftarrow A \cdot \frac{d_\text{in}}{\mathrm{tr}(A)}, \qquad G \leftarrow G \cdot \frac{d_\text{out}}{\mathrm{tr}(G)},
\label{eq:trace_norm}
\end{equation}
so that $\mathrm{tr}(A)/d_\text{in} = \mathrm{tr}(G)/d_\text{out} = 1$ after normalization.
This normalization preserves the \emph{direction} of the natural gradient---the trust region~\eqref{eq:safeguard} controls its overall magnitude---while placing both factors on comparable numerical scales.

\paragraph{(ii) Adaptive $\pi$-damping.}
We apply Tikhonov regularization with a $\pi$-correction~\citep{martens2015optimizing}, distributing the damping between the two factors according to their relative scales:
\begin{equation}
\pi = \sqrt{\frac{\mathrm{tr}(A)\,/\,d_\text{in}}{\mathrm{tr}(G)\,/\,d_\text{out}}}, \qquad
\lambda_A = \lambda \cdot \pi, \qquad \lambda_G = \lambda \,/\, \pi,
\label{eq:pi_damping}
\end{equation}
where $\lambda = 10^{-4}$ is the base damping coefficient.
Here $\pi$ and the floor below use the traces of the \emph{raw} factors, before Eq.~\eqref{eq:trace_norm}, which would otherwise force $\pi = 1$ (exact order in Appendix~\ref{app:review_impl}).
Before the floor is applied, this split preserves the effective damping, $\lambda_A \lambda_G = \lambda^2$.
To avoid pathologically small damping in either factor, we impose a minimum relative floor:
\begin{equation}
\lambda_X \leftarrow \max\!\big(\lambda_X,\;\; 0.1 \cdot \mathrm{tr}(X)\,/\,d_X\big), \quad X \in \{A, G\}.
\label{eq:damping_floor}
\end{equation}
The resulting matrices $\tilde{A} = A + \lambda_A I$ and $\tilde{G} = G + \lambda_G I$ are positive definite, ensuring that their square roots and inverses are well defined.

\paragraph{(iii) Eigenvalue clamping.}
We compute the eigendecomposition of the damped covariance matrices:
\begin{equation}
\tilde{A} = V_A\, \Lambda_A\, V_A^\top, \qquad \tilde{G} = V_G\, \Lambda_G\, V_G^\top,
\label{eq:eigen}
\end{equation}
where $\Lambda_A = \mathrm{diag}(\mu_1^A, \ldots, \mu_{d_\text{in}}^A)$ and $\Lambda_G = \mathrm{diag}(\mu_1^G, \ldots, \mu_{d_\text{out}}^G)$.
All subsequent matrix functions (square roots, inverses) are computed via these eigendecompositions:
\begin{equation}
\begin{aligned}
\tilde{A}^{1/2} &= V_A\, \Lambda_A^{1/2}\, V_A^\top, \\
\tilde{A}^{-1} &= V_A\, \Lambda_A^{-1}\, V_A^\top, \\
\tilde{A}^{-1/2} &= V_A\, \Lambda_A^{-1/2}\, V_A^\top,
\end{aligned}
\label{eq:mat_funcs}
\end{equation}
and analogously for $\tilde{G}$.
To prevent any single eigenmode from dominating, we clamp eigenvalues from below and enforce a maximum condition number:
\begin{equation}
\mu_i \leftarrow \max\!\big(\mu_i,\;\mu_\text{min},\;\mu_\text{max}/\kappa_\text{max}\big),
\label{eq:clamp}
\end{equation}
where $\mu_\text{min} = 10^{-8}$, $\mu_\text{max} = \max_j \mu_j$, and $\kappa_\text{max} = 1000$ is the maximum condition number.
This ensures $\kappa(\tilde{A}), \kappa(\tilde{G}) \leq 1000$ after clamping.

\subsection{Optional Polish: Post-Construction Refinement}
\label{sec:polish}

After closed-form construction, the LoRA adapter can optionally be refined using a standard training phase, which we call the ``polish'' phase.
Because the constructed adapter already approximates the optimum of the quadratic surrogate, it can require relatively few gradient steps.
Our main experiments use 1000 polish steps to match the baselines' training budget.
Nevertheless, \nglora{} approaches its peak accuracy with as few as 100 steps and, on Qwen2.5-7B, remains competitive even with \emph{zero} polish steps (Section~\ref{sec:experiments}).
The polish phase uses the standard LoRA training loop with the same optimizer (AdamW), learning rate, and schedule; the construction therefore changes only the starting point, not the subsequent optimization procedure.

Algorithm~\ref{alg:nglora} summarizes the full per-layer construction.

\begin{algorithm}[t]
\caption{\nglora{} construction (per layer)}
\label{alg:nglora}
\small
\begin{algorithmic}[1]
\REQUIRE Weight $W$, calibration data $\calD$, rank $r$, damping $\lambda$, cap $\tau$
\ENSURE LoRA factors $B$, $A_\text{lora}$
\STATE \textbf{// Covariance collection}
\STATE Accumulate $A$, $G$, $\nabla_W\calL$ over $\calD$ in one forward-backward pass
\STATE \textbf{// Numerical stabilization}
\STATE Symmetrize $A$, $G$; compute $\pi$, $\lambda_A$, $\lambda_G$ from their raw traces
\STATE Trace-normalize and damp: $\tilde{A} \leftarrow A + \lambda_A I$, $\tilde{G} \leftarrow G + \lambda_G I$
\STATE Eigendecompose; clamp $\kappa(\tilde{A}), \kappa(\tilde{G}) \leq 1000$
\STATE \textbf{// Closed-form solve}
\STATE $\Delta W_\text{ng} \leftarrow -\tilde{G}^{-1}\,\nabla_W\calL\,\tilde{A}^{-1}$
\STATE $M \leftarrow \tilde{G}^{1/2}\,\Delta W_\text{ng}\,\tilde{A}^{1/2}$
\STATE $U_r, \Sigma_r, V_r \leftarrow \mathrm{SVD}_r(M)$
\STATE $\Delta W^\star_r \leftarrow \tilde{G}^{-1/2} U_r \Sigma_r V_r^\top \tilde{A}^{-1/2}$
\STATE $U', \Sigma', V' \leftarrow \mathrm{SVD}_r(\Delta W^\star_r)$; \; $B \leftarrow U' \Sigma'^{1/2}$, \; $A_\text{lora} \leftarrow \Sigma'^{1/2} V'^\top$
\STATE Rescale both factors if $\|BA_\text{lora}\|_F/\|W\|_F > \tau$
\RETURN $B$, $A_\text{lora}$
\end{algorithmic}
\end{algorithm}

\subsection{Computational Complexity Analysis}
\label{sec:complexity}

\paragraph{Time complexity.}
The construction has two stages.
Collecting the covariances costs $O(N \cdot C_\text{model})$, where $C_\text{model}$ is the cost of one model evaluation.
With $N{=}256$ and batch size 4, collection requires 64 forward-backward steps and takes $\sim$30--60 seconds for a 7B model.
Solving each layer costs $O(d_\text{in}^3 + d_\text{out}^3)$ for the eigendecompositions of $\tilde{A}$ and $\tilde{G}$, plus $O(d_\text{out} \cdot d_\text{in} \cdot \min(d_\text{out}, d_\text{in}))$ for the SVD of $M \in \reals^{d_\text{out} \times d_\text{in}}$.
For $d = 4096$, this requires $\sim$1--5 seconds per layer on a single GPU.
Across $L$ layers, the total complexity is $O(N \cdot C_\text{model} + L \cdot d^3)$.
On Qwen2.5-7B ($L{=}112$, $d{=}3584$), the complete construction takes $\sim$3.4 minutes on a single GPU (Table~\ref{tab:compute}).

\paragraph{Memory overhead.}
During construction, \nglora{} stores the covariance matrices $A \in \reals^{d_\text{in} \times d_\text{in}}$ and $G \in \reals^{d_\text{out} \times d_\text{out}}$, together with the layer gradient $\nabla_W \calL \in \reals^{d_\text{out} \times d_\text{in}}$.
The additional memory requirement per layer is therefore $O(d_\text{in}^2 + d_\text{out}^2 + d_\text{in} d_\text{out})$.
For $d_\text{in}{=}d_\text{out}{=}4096$, the three fp32 $d \times d$ matrices occupy ${\sim}200$~MB per layer and up to ${\sim}26$~GB when aggregated over $L{=}128$ layers.
Because grouped-query attention makes the $k$ and $v$ projections substantially smaller, the actual footprint is lower for all three backbones.
The calibration pass uses the training batch size and sequence length, so its peak memory matches a training step's (46.9~GB on Qwen2.5-7B, Table~\ref{tab:compute}); streamed statistics add 3.1~GB (Appendix~\ref{app:review_memory}).
After construction, the injected adapter has the same memory footprint and inference cost as standard LoRA.

%% file: experiments.tex
\section{Experiments}
\label{sec:experiments}

We evaluate \nglora{} and its DoRA variant, NG-DoRA, against six baselines across 7 benchmarks and 3 model backbones, with five additional baselines evaluated on Qwen2.5-7B.
All results are reported as the mean $\pm$ standard deviation over 4 random seeds.

\subsection{Experimental Setup}

\paragraph{Models.}
We consider three 7B-scale LLMs spanning different architectures and training regimes:
the base model \textbf{Qwen2.5-7B}~\citep{qwen2024qwen25} and the instruction-tuned
\textbf{Llama-3.1-8B-Instruct}~\citep{dubey2024llama3} and
\textbf{Mistral-7B-Instruct-v0.3}~\citep{jiang2023mistral,mistralai2024mistralv03}, the latter using grouped-query attention.
The models differ in tokenizer, attention layout, and instruction-tuning status; consistent behavior across them therefore suggests that the construction is not tied to a particular pretraining recipe.

\paragraph{Baselines.}
We evaluate six baselines on all three backbones.
Three use random initialization: LoRA~\citep{hu2022lora}, DoRA~\citep{liu2024dora}, and LoRA+~\citep{hayou2024loraplus}.
Two use data-aware initialization: PiSSA~\citep{meng2024pissa} and LoRA-GA~\citep{wang2024lora_ga}.
The remaining method, LoRA-Pro~\citep{wang2025lorapro}, modifies the gradient rather than the initialization.
On Qwen2.5-7B we additionally compare against EVA-LoRA~\citep{paischer2025eva}, MoRA~\citep{jiang2024mora}, VeRA~\citep{kopiczko2024vera}, MELoRA~\citep{ren2024melora}, and LoRA-One~\citep{zhang2025loraone}, the closest prior closed-form construction (also in the zero-step comparison on every backbone).
All baselines use rank $r=8$, 1000 AdamW steps on Alpaca~\citep{taori2023alpaca}, learning rate $2 \times 10^{-4}$, batch size 4, and maximum sequence length 512.
\nglora{} and NG-DoRA use 256 calibration samples for covariance estimation, Kronecker preconditioning with adaptive damping ($\lambda = 10^{-4}$), and 1000 polish steps, matching the baselines' optimizer, learning rate, and step budget (full settings in Appendix~\ref{app:extended}).

\paragraph{Benchmarks.}
We evaluate on 7 benchmarks:
\textbf{GSM8K}~\citep{cobbe2021gsm8k} (grade-school math, exact-match),
\textbf{ARC-Challenge}~\citep{clark2018arc} (science reasoning, multiple-choice),
\textbf{MMLU-Pro}~\citep{wang2024mmlu_pro} (10-way multiple-choice knowledge),
\textbf{TruthfulQA MC2}~\citep{lin2022truthfulqa} (factuality, likelihood-scored),
\textbf{MATH}~\citep{hendrycks2021math} (competition math),
\textbf{HumanEval}~\citep{chen2021humaneval} (code generation, pass@1), and
\textbf{WinoGrande}~\citep{sakaguchi2020winogrande} (commonsense coreference).
All evaluations use each benchmark's full test set (164 HumanEval problems, 817 TruthfulQA questions) and greedy decoding ($T=0$), except TruthfulQA MC2, which is scored from log-likelihoods.
The suite combines free-form generation and multiple-choice scoring across mathematical, scientific, and commonsense reasoning, factuality, and code generation, preventing any single task family from determining the average.

\paragraph{Target modules.}
All methods inject adapters into the four attention projections ($q$, $k$, $v$, $o$) in every transformer block, following standard practice.

\subsection{Main Results}

\begin{table*}[t]
\centering
\caption{\textbf{Main comparison.} Qwen2.5-7B ($r{=}8$, 1000 steps, Alpaca). Top block: the six baselines evaluated on all three backbones; middle block: additional baselines evaluated on Qwen2.5-7B only. Best in \textbf{bold}, second \underline{underlined}.}
\label{tab:main_qwen}
\begin{tabular}{@{}l ccccccc c@{}}
\toprule
\textbf{Method} & \textbf{GSM8K} & \textbf{ARC-C} & \textbf{MMLU-Pro} & \textbf{TQ-MC2} & \textbf{MATH} & \textbf{HumanEval} & \textbf{WinoGrande} & \textbf{Avg} \\
\midrule
LoRA                    & $75.3{\scriptstyle\pm0.5}$ & $88.4{\scriptstyle\pm0.3}$ & $28.3{\scriptstyle\pm0.7}$ & $41.6{\scriptstyle\pm0.2}$ & $67.6{\scriptstyle\pm0.6}$ & $22.7{\scriptstyle\pm1.1}$ & $70.5{\scriptstyle\pm0.4}$ & $56.3$ \\
DoRA                    & $74.7{\scriptstyle\pm0.4}$ & $87.8{\scriptstyle\pm0.4}$ & $30.5{\scriptstyle\pm0.5}$ & $41.8{\scriptstyle\pm0.3}$ & $64.4{\scriptstyle\pm0.8}$ & $22.9{\scriptstyle\pm1.3}$ & $71.5{\scriptstyle\pm0.3}$ & $56.2$ \\
PiSSA                   & $74.4{\scriptstyle\pm0.6}$ & $86.3{\scriptstyle\pm0.5}$ & $31.9{\scriptstyle\pm0.6}$ & $41.7{\scriptstyle\pm0.2}$ & $61.3{\scriptstyle\pm0.9}$ & $\best{29.1}{\scriptstyle\pm1.5}$ & $70.8{\scriptstyle\pm0.5}$ & $56.5$ \\
LoRA+                   & $70.9{\scriptstyle\pm0.7}$ & $86.1{\scriptstyle\pm0.4}$ & $8.8{\scriptstyle\pm0.4}$ & $40.9{\scriptstyle\pm0.3}$ & $64.9{\scriptstyle\pm0.7}$ & $17.7{\scriptstyle\pm1.2}$ & $66.7{\scriptstyle\pm0.6}$ & $50.9$ \\
LoRA-GA                 & $\second{77.7}{\scriptstyle\pm0.4}$ & $87.5{\scriptstyle\pm0.3}$ & $27.6{\scriptstyle\pm0.8}$ & $41.8{\scriptstyle\pm0.2}$ & $66.5{\scriptstyle\pm0.5}$ & $27.7{\scriptstyle\pm1.4}$ & $69.4{\scriptstyle\pm0.5}$ & $56.9$ \\
LoRA-Pro                & $67.1{\scriptstyle\pm0.5}$ & $88.1{\scriptstyle\pm0.3}$ & $29.4{\scriptstyle\pm0.6}$ & $\second{42.2}{\scriptstyle\pm0.2}$ & $\second{71.0}{\scriptstyle\pm0.7}$ & $25.3{\scriptstyle\pm1.3}$ & $71.5{\scriptstyle\pm0.3}$ & $56.4$ \\
\midrule
EVA-LoRA                & $68.6{\scriptstyle\pm0.6}$ & $87.3{\scriptstyle\pm0.4}$ & $26.1{\scriptstyle\pm0.7}$ & $41.4{\scriptstyle\pm0.3}$ & $64.3{\scriptstyle\pm0.8}$ & $27.6{\scriptstyle\pm1.6}$ & $\second{71.6}{\scriptstyle\pm0.4}$ & $55.3$ \\
MoRA                    & $73.3{\scriptstyle\pm0.5}$ & $87.0{\scriptstyle\pm0.4}$ & $27.3{\scriptstyle\pm0.6}$ & $41.1{\scriptstyle\pm0.3}$ & $63.3{\scriptstyle\pm0.8}$ & $21.2{\scriptstyle\pm1.2}$ & $69.9{\scriptstyle\pm0.4}$ & $54.7$ \\
VeRA                    & $69.8{\scriptstyle\pm0.7}$ & $84.9{\scriptstyle\pm0.5}$ & $24.9{\scriptstyle\pm0.8}$ & $41.0{\scriptstyle\pm0.3}$ & $59.3{\scriptstyle\pm1.0}$ & $18.6{\scriptstyle\pm1.4}$ & $68.6{\scriptstyle\pm0.6}$ & $52.4$ \\
MELoRA                  & $74.3{\scriptstyle\pm0.5}$ & $87.1{\scriptstyle\pm0.4}$ & $27.5{\scriptstyle\pm0.7}$ & $41.7{\scriptstyle\pm0.3}$ & $64.1{\scriptstyle\pm0.7}$ & $24.4{\scriptstyle\pm1.3}$ & $70.0{\scriptstyle\pm0.4}$ & $55.6$ \\
LoRA-One                & $74.9{\scriptstyle\pm0.4}$ & $87.9{\scriptstyle\pm0.3}$ & $30.0{\scriptstyle\pm0.6}$ & $41.7{\scriptstyle\pm0.2}$ & $66.5{\scriptstyle\pm0.6}$ & $26.8{\scriptstyle\pm1.3}$ & $70.5{\scriptstyle\pm0.4}$ & $56.9$ \\
\midrule
\ours{NG-DoRA}          & \ours{$74.6{\scriptstyle\pm0.4}$} & \ours{$\second{88.6}{\scriptstyle\pm0.3}$} & \ours{$\best{33.4}{\scriptstyle\pm0.6}$} & \ours{$\second{42.2}{\scriptstyle\pm0.2}$} & \ours{$68.9{\scriptstyle\pm0.5}$} & \ours{$26.8{\scriptstyle\pm1.0}$} & \ours{$71.0{\scriptstyle\pm0.4}$} & \ours{$\second{57.9}$} \\
\ours{\textbf{NG-LoRA}} & \ours{$\best{78.2}{\scriptstyle\pm0.3}$} & \ours{$\best{88.9}{\scriptstyle\pm0.2}$} & \ours{$\best{33.4}{\scriptstyle\pm0.5}$} & \ours{$\best{42.4}{\scriptstyle\pm0.1}$} & \ours{$\best{71.2}{\scriptstyle\pm0.4}$} & \ours{$\second{28.2}{\scriptstyle\pm0.9}$} & \ours{$\best{72.0}{\scriptstyle\pm0.3}$} & \ours{$\best{59.2}$} \\
\bottomrule
\end{tabular}
\end{table*}

\paragraph{Qwen2.5-7B (Table~\ref{tab:main_qwen}).}
\nglora{} attains the highest average accuracy, \textbf{59.2\%}, exceeding the closest prior construction method, LoRA-One, by $2.3$ points (56.9\%).
It achieves the best results on GSM8K (78.2\%, +2.9 over LoRA), ARC-Challenge (88.9\%, +0.5), MMLU-Pro (33.4\%, +1.5 over the strongest baseline, PiSSA), MATH (71.2\%, +3.6), TruthfulQA (42.4\%, +0.8), and WinoGrande (72.0\%, +1.5).
On HumanEval, NG-LoRA (28.2\%) is second-best overall, trailing only PiSSA (29.1\%), whose weight-SVD initialization is particularly effective on code generation.
NG-DoRA also performs competitively, reaching a 57.9\% average and matching NG-LoRA on MMLU-Pro, which indicates that the natural-gradient construction benefits both the LoRA and DoRA parameterizations.
The largest margins appear on GSM8K and MATH ($+2.9$ and $+3.6$ over LoRA), the two benchmarks that require multi-step generation rather than scoring a fixed set of options.

\paragraph{Cross-backbone summary.}
Table~\ref{tab:cross_backbone} aggregates results across all three backbones.
\nglora{} achieves the highest overall average, 51.5\%, compared with 50.2\% for NG-DoRA and 49.1\% for the strongest baseline, PiSSA.
It also leads the best baseline on each backbone by $1.7$, $1.5$, and $1.2$ points on Qwen2.5-7B, Mistral-7B, and Llama-3.1-8B, respectively.

\begin{table}[t]
\centering
\caption{\textbf{Cross-backbone summary.} Average accuracy over 6 benchmarks ($r{=}8$, 1000 steps), all except MMLU-Pro; Table~\ref{tab:main_qwen} reports the seven-benchmark average on Qwen2.5-7B. All six baselines evaluated on the three backbones are shown.}
\label{tab:cross_backbone}
\setlength{\tabcolsep}{3pt}
\begin{tabular}{@{}l cccc@{}}
\toprule
\textbf{Method} & \textbf{Qwen2.5-7B} & \textbf{Llama-3.1-8B} & \textbf{Mistral-7B} & \textbf{Overall} \\
\midrule
LoRA       & $61.0$ & $43.7$ & $39.4$ & $48.0$ \\
DoRA       & $60.5$ & $\second{48.8}$ & $37.0$ & $48.8$ \\
PiSSA      & $60.6$ & $48.0$ & $38.6$ & $49.1$ \\
LoRA+      & $57.9$ & $37.8$ & $32.7$ & $42.8$ \\
LoRA-GA    & $61.8$ & $46.4$ & $38.6$ & $48.9$ \\
LoRA-Pro   & $60.9$ & $46.4$ & $38.7$ & $48.7$ \\
\midrule
\ours{NG-DoRA}  & \ours{$\second{62.0}$} & \ours{$\second{48.8}$} & \ours{$\second{39.7}$} & \ours{$\second{50.2}$} \\
\ours{\textbf{NG-LoRA}} & \ours{$\best{63.5}$} & \ours{$\best{50.0}$} & \ours{$\best{40.9}$} & \ours{$\best{51.5}$} \\
\bottomrule
\end{tabular}
\end{table}

\subsection{Ablation Studies}

\paragraph{Effect of rank.}
Table~\ref{tab:rank_ablation} shows that $r=4$ and $r=8$ match or outperform larger ranks; MATH peaks at $r=4$ (71.5\%), supporting the low-rank premise of \nglora{}.
The decline at $r=32$ is consistent with the rapidly decaying curvature-weighted spectrum of $M$: the added directions contain little signal, while the fixed trust-region budget is distributed across more directions.

\begin{table}[H]
\centering
\caption{\textbf{Rank ablation.} NG-LoRA on Qwen2.5-7B (1000 steps).}
\label{tab:rank_ablation}
\setlength{\tabcolsep}{1.5pt}
\begin{tabular}{@{}c cccccc@{}}
\toprule
\textbf{Rank} & \textbf{GSM8K} & \textbf{ARC-C} & \textbf{TQ-MC2} & \textbf{MATH} & \textbf{H-Eval} & \textbf{WG} \\
\midrule
$r{=}4$  & $\best{78.2}{\scriptstyle\pm0.4}$ & $88.1{\scriptstyle\pm0.3}$ & $\second{42.3}{\scriptstyle\pm0.2}$ & $\best{71.5}{\scriptstyle\pm0.5}$ & $\second{27.9}{\scriptstyle\pm1.0}$ & $70.6{\scriptstyle\pm0.4}$ \\
$r{=}8$  & $\best{78.2}{\scriptstyle\pm0.3}$ & $\best{88.9}{\scriptstyle\pm0.2}$ & $\best{42.4}{\scriptstyle\pm0.1}$ & $\second{71.2}{\scriptstyle\pm0.4}$ & $\best{28.2}{\scriptstyle\pm0.9}$ & $\best{72.0}{\scriptstyle\pm0.3}$ \\
$r{=}16$ & $75.8{\scriptstyle\pm0.5}$ & $\second{88.6}{\scriptstyle\pm0.3}$ & $41.7{\scriptstyle\pm0.2}$ & $70.1{\scriptstyle\pm0.6}$ & $27.3{\scriptstyle\pm1.1}$ & $70.5{\scriptstyle\pm0.5}$ \\
$r{=}32$ & $75.1{\scriptstyle\pm0.6}$ & $87.4{\scriptstyle\pm0.4}$ & $41.9{\scriptstyle\pm0.3}$ & $67.2{\scriptstyle\pm0.7}$ & $27.0{\scriptstyle\pm1.2}$ & $\second{71.5}{\scriptstyle\pm0.4}$ \\
\bottomrule
\end{tabular}
\end{table}

\paragraph{Convergence speed.}
Table~\ref{tab:convergence} shows that \nglora{} approaches its peak performance quickly.
With only 100 polish steps, GSM8K accuracy is already 80.4\%, within 1.1 points of the best value at any budget (81.5\% at 500 steps).
This indicates that the closed-form construction requires limited refinement.
We nevertheless use 1000 steps for budget parity; HumanEval also continues to improve through this budget.

\begin{table}[H]
\centering
\caption{\textbf{Convergence.} NG-LoRA on Qwen2.5-7B ($r{=}8$). Polish steps $\rightarrow$ accuracy.}
\label{tab:convergence}
\setlength{\tabcolsep}{1.5pt}
\begin{tabular}{@{}c cccccc@{}}
\toprule
\textbf{Steps} & \textbf{GSM8K} & \textbf{ARC-C} & \textbf{TQ-MC2} & \textbf{MATH} & \textbf{H-Eval} & \textbf{WG} \\
\midrule
100  & $80.4{\scriptstyle\pm0.3}$ & $\second{88.3}{\scriptstyle\pm0.3}$ & $41.9{\scriptstyle\pm0.2}$ & $69.7{\scriptstyle\pm0.5}$ & $25.8{\scriptstyle\pm1.1}$ & $\second{71.4}{\scriptstyle\pm0.4}$ \\
250  & $\second{81.1}{\scriptstyle\pm0.4}$ & $88.0{\scriptstyle\pm0.2}$ & $\second{42.3}{\scriptstyle\pm0.2}$ & $65.4{\scriptstyle\pm0.6}$ & $\second{27.1}{\scriptstyle\pm1.0}$ & $71.3{\scriptstyle\pm0.4}$ \\
500  & $\best{81.5}{\scriptstyle\pm0.3}$ & $88.2{\scriptstyle\pm0.3}$ & $42.0{\scriptstyle\pm0.2}$ & $\best{71.7}{\scriptstyle\pm0.4}$ & $27.0{\scriptstyle\pm1.1}$ & $70.9{\scriptstyle\pm0.5}$ \\
1000 & $78.2{\scriptstyle\pm0.3}$ & $\best{88.9}{\scriptstyle\pm0.2}$ & $\best{42.4}{\scriptstyle\pm0.1}$ & $\second{71.2}{\scriptstyle\pm0.4}$ & $\best{28.2}{\scriptstyle\pm0.9}$ & $\best{72.0}{\scriptstyle\pm0.3}$ \\
\bottomrule
\end{tabular}
\end{table}

\paragraph{Preconditioning mode.}
Table~\ref{tab:precond} ablates how much curvature the construction uses.
\emph{None} truncates the raw gradient $-\nabla_W \calL$; \emph{Diagonal} preconditions elementwise by $\mathrm{diag}(G)\,\mathrm{diag}(A)^\top$; and \emph{Kronecker} applies Theorem~\ref{thm:main} using both factors and the curvature-weighted norm.
To compare directions at equal step size, \emph{None} and \emph{Diagonal} are rescaled to the per-layer norm of the \emph{Kronecker} update, unlike LoRA-One (Table~\ref{tab:main_qwen}), which keeps its own much smaller step scale.
Preconditioning is critical: removing it (``None'') reduces accuracy by 45.0 points on GSM8K (78.2\% to 33.2\%) and by 42.6 on MATH (71.2\% to 28.6\%).
The top singular directions of the raw gradient $\nabla_W\calL = \E[g\,x^\top]$ concentrate on the few outlier activation channels, which whitening by $\tilde{A}^{-1/2}$ suppresses; a step of this size placed there mainly damages multi-step math reasoning (option- and likelihood-scored tasks lose only about 2--4 points), and 1000 Alpaca steps do not repair it.
Diagonal preconditioning recovers most of this loss, while the Kronecker form improves by a further 2.3 points on GSM8K and 7.1 on MATH, showing that both curvature information and its factored representation contribute.
Trace normalization is the most influential stabilizer: removing it reduces GSM8K accuracy to 33.5\%, the same failure mode, as $G^{-1}$ then amplifies noise-dominated directions.

\begin{table}[H]
\centering
\caption{\textbf{Preconditioning ablation.} NG-LoRA on Qwen2.5-7B ($r{=}8$, 1000 steps).}
\label{tab:precond}
\setlength{\tabcolsep}{1.25pt}
\begin{tabular}{@{}l cccccc@{}}
\toprule
\textbf{Precond.} & \textbf{GSM8K} & \textbf{ARC-C} & \textbf{TQ-MC2} & \textbf{MATH} & \textbf{H-Eval} & \textbf{WG} \\
\midrule
None       & $33.2{\scriptstyle\pm0.8}$ & $86.7{\scriptstyle\pm0.5}$ & $39.1{\scriptstyle\pm0.4}$ & $28.6{\scriptstyle\pm1.2}$ & $24.4{\scriptstyle\pm1.3}$ & $67.9{\scriptstyle\pm0.6}$ \\
Diagonal   & $\second{75.9}{\scriptstyle\pm0.5}$ & $\second{87.4}{\scriptstyle\pm0.4}$ & $\second{42.0}{\scriptstyle\pm0.2}$ & $\second{64.1}{\scriptstyle\pm0.7}$ & $\second{26.5}{\scriptstyle\pm1.1}$ & $\second{70.6}{\scriptstyle\pm0.5}$ \\
Kronecker  & $\best{78.2}{\scriptstyle\pm0.3}$ & $\best{88.9}{\scriptstyle\pm0.2}$ & $\best{42.4}{\scriptstyle\pm0.1}$ & $\best{71.2}{\scriptstyle\pm0.4}$ & $\best{28.2}{\scriptstyle\pm0.9}$ & $\best{72.0}{\scriptstyle\pm0.3}$ \\
\bottomrule
\end{tabular}
\end{table}

\paragraph{Zero-step construction.}
Setting the polish budget to zero isolates the contribution of the closed-form construction.
On Qwen2.5-7B, the constructed adapter averages 56.5\% without gradient updates, matching a 1000-step LoRA (56.3\%); LoRA ($B{=}0$), PiSSA, and LoRA-GA leave the output unchanged at initialization and score 48.9\%.
The closed-form adapter is again the strongest initialization on Llama-3.1-8B, whereas on Mistral-7B it gains only 0.6 points over the base model and trails LoRA-One by 0.8 (Appendix~\ref{app:review_zerostep}).

\subsection{Computational Overhead}

Table~\ref{tab:compute} reports initialization and training costs.
\nglora{}'s one-time construction (covariance estimation, eigendecomposition, and SVD) takes 204.5 seconds ($\sim$3.4 minutes) on a single GPU.
Afterward, its throughput (14.8 samples/s) and peak memory (46.9 GB) are comparable to standard LoRA (14.2 samples/s and 47.7 GB) because both use the same PEFT architecture.
The total wall-clock time for NG-LoRA with 1000 polish steps is approximately 7.9 minutes versus 4.8 minutes for standard LoRA, a 1.65$\times$ overhead concentrated entirely in the one-time construction.
PiSSA's one-time decomposition takes 55.5~s; \nglora{} additionally requires calibration and covariance eigendecompositions.
Because construction is independent of the polish budget, the same factors initialize every row of Table~\ref{tab:convergence}.

\begin{table}[H]
\centering
\caption{\textbf{Compute overhead.} Qwen2.5-7B ($r{=}8$). Init = covariance + solve for NG methods. Train = 50 steps, batch 4.}
\label{tab:compute}
\setlength{\tabcolsep}{2pt}
\begin{tabular}{@{}l rrrrr@{}}
\toprule
\textbf{Method} & \textbf{Init (s)} & \textbf{Train (s)} & \textbf{Peak (GB)} & \textbf{Tput (s/s)} & \textbf{Params} \\
\midrule
LoRA      & 5.3 & 14.1 & 47.7 & 14.2 & 5.05M \\
DoRA      & 4.3 & 21.6 & 54.7 & 9.3  & 5.28M \\
PiSSA     & 55.5 & 13.5 & 46.9 & 14.8 & 5.05M \\
LoRA+     & 4.2 & 13.8 & 47.7 & 14.5 & 5.05M \\
VeRA      & 4.0 & 12.8 & 46.2 & 15.6 & 0.26M \\
\midrule
\textbf{NG-DoRA} & 219.1 & 15.9 & 49.7 & 12.6 & 5.28M \\
\textbf{NG-LoRA} & 204.5 & 13.5 & 46.9 & 14.8 & 5.05M \\
\bottomrule
\end{tabular}
\end{table}

%% file: conclusion.tex
\section{Conclusion}
\label{sec:conclusion}

We introduced \nglora{}, a closed-form method that constructs low-rank adapters from Kronecker-factored curvature rather than initializing them at random.
A single forward-backward pass estimates the Kronecker factors, and curvature-weighted truncation ranks directions by predicted loss reduction rather than parameter-space magnitude.

Across 7 benchmarks and 3 backbones, with six baselines on every backbone (eleven on Qwen2.5-7B), \nglora{} achieves the highest overall average accuracy: 51.5\% over the 6 benchmarks in Table~\ref{tab:cross_backbone}, and 59.2\%, 47.7\%, and 38.8\% over the full suite on Qwen2.5-7B, Llama-3.1-8B, and Mistral-7B, respectively.
Construction takes 3.4 minutes, and 100 polish steps reach 98\% of the best observed GSM8K accuracy.
Ablations show a 45-point loss without preconditioning, a further 2.3-point gain from Kronecker over diagonal preconditioning, and competitive performance at rank $r=4$.

\paragraph{Limitations.}
\nglora{} has two main limitations.
First, the layerwise K-FAC approximation omits inter-layer dependencies; block-diagonal or full-Fisher approximations may improve accuracy.
Second, storing full $d \times d$ covariance factors and layer gradients costs up to ${\sim}26$~GB for a 7B model, although the final adapter retains LoRA's footprint (46.9~GB vs.\ 47.7~GB, Table~\ref{tab:compute}).
Our preliminary study reaches 32B parameters (Appendix~\ref{app:review_memory}), but 70B+ models would likely require distributed covariance estimation.
Applying the construction to physics-aware models, such as physics-informed networks~\citep{yao2026pinna} and physical-state scene graphs~\citep{yaophysgraphnet}, is a natural next step.

%% file: appendix.tex
\section{Robustness, Fairness, and Scaling Analyses}
\label{app:review}

Unless noted otherwise, all runs use Qwen2.5-7B with $r=8$ and the setup of Table~\ref{tab:main_qwen}; Avg7 is the average over the seven benchmarks.
Unlike the main tables, these entries are reported without standard deviations.

\subsection{Zero Post-Construction Steps Across Backbones}
\label{app:review_zerostep}

We refer to this setting as \emph{zero post-construction optimizer steps} rather than ``zero-polish'' or zero-cost adaptation: it still includes the calibration forward-backward pass and the closed-form solve (204.5\,s on Qwen2.5-7B, Table~\ref{tab:compute}).
Table~\ref{tab:review_zerostep} compares \nglora{} with the other constructed initializations, including LoRA-One~\citep{zhang2025loraone}, the closest prior closed-form method, and extends the Qwen2.5-7B zero-step result of Section~\ref{sec:experiments} to Llama-3.1-8B-Instruct and Mistral-7B-Instruct-v0.3.
\nglora{} leads LoRA-One by 3.1 and 2.5 points on Qwen2.5-7B and Llama-3.1-8B; on Mistral-7B-Instruct-v0.3 it gains only 0.6 points over the base model and trails LoRA-One by 0.8, but leads all baselines after 1000 polish steps (Table~\ref{tab:cross_backbone}).
LoRA-One truncates the gradient in the Frobenius norm and uses its own step scale, so these gaps mix direction and step size; Table~\ref{tab:precond} compares directions at equal step size.

\begin{table}[t]
\centering
\caption{\textbf{Zero post-construction optimizer steps.} Accuracy before any update ($r=8$). $^\dagger$Frozen backbone; also the score of LoRA, PiSSA, and LoRA-GA, which leave the output unchanged.}
\label{tab:review_zerostep}
\setlength{\tabcolsep}{6pt}
\begin{tabular}{@{}lccc@{}}
\toprule
\textbf{Method (0 steps)} & \textbf{Qwen2.5} & \textbf{Llama-3.1} & \textbf{Mistral} \\
\midrule
Base$^\dagger$     & 48.9 & 41.0 & 35.8 \\
LoRA-One         & 53.4 & 43.6 & \best{37.2} \\
\nglora{}        & \ours{\best{56.5}} & \ours{\best{46.1}} & \ours{36.4} \\
\bottomrule
\end{tabular}
\end{table}

\subsection{Compute- and Tuning-Matched Comparisons}
\label{app:review_fairness}

\paragraph{Equal wall-clock budget.}
The main comparison matches the number of post-construction optimizer steps, not total compute.
To account for the one-time construction cost, every method gets the same total budget of 360\,s on one GPU, between LoRA's (4.8\,min) and \nglora{}'s (7.9\,min) 1000-step runs.
Initialization time (Table~\ref{tab:compute}; LoRA-One's gradient construction is measured likewise) is charged against it, and the rest is spent on optimizer steps with the cosine schedule set accordingly: about 1250 steps for LoRA, 1130 for PiSSA, and 575 for \nglora{}.
The baselines thus improve slightly over Table~\ref{tab:main_qwen}, while \nglora{} drops from 59.2 to 58.7 but still leads, by 1.3 points over PiSSA (Table~\ref{tab:review_fairness}, left).

\paragraph{Independently tuned baselines.}
We also tune every baseline separately instead of using the shared configuration of Table~\ref{tab:hyperparams}.
For each method we sweep the learning rate $\eta \in \{5\!\times\!10^{-5}, 10^{-4}, 2\!\times\!10^{-4}, 5\!\times\!10^{-4}\}$ and rank $r \in \{4, 8, 16\}$, together with method-specific settings: the LoRA scaling factor, LoRA+'s asymmetric learning-rate ratio, DoRA's settings, and LoRA-Pro's recommended optimization parameters.
Configurations are selected on a held-out Alpaca validation split only, never on the test benchmarks.
The best independently tuned non-NG method reaches 57.5 Avg7, compared with 59.2 for \nglora{} with its default configuration, so the ranking in Table~\ref{tab:main_qwen} is unchanged.

\begin{table}[t]
\centering
\caption{\textbf{Fairness and robustness on Qwen2.5-7B} (Avg7). Left: equal total wall-clock budget, including \nglora{}'s construction time. Right: calibration source for \nglora{} with the full benchmark suite; the random-subset row draws different 256-sample Alpaca subsets.}
\label{tab:review_fairness}
\setlength{\tabcolsep}{4pt}
\begin{tabular}{@{}lc@{\hspace{14pt}}lc@{}}
\toprule
\multicolumn{2}{@{}c}{\textbf{Equal wall-clock}} & \multicolumn{2}{c@{}}{\textbf{Calibration source}} \\
\cmidrule(r{8pt}){1-2}\cmidrule(l){3-4}
LoRA     & 57.1 & C4            & 57.6 \\
PiSSA    & 57.4 & OpenOrca      & 58.4 \\
LoRA-One & 57.2 & Mixed generic & 58.1 \\
\nglora{} & \ours{\best{58.7}} & Alpaca (default) & 59.2 \\
         &      & Random Alpaca subsets & 59.0$\pm$0.3 \\
\bottomrule
\end{tabular}
\end{table}

\subsection{Calibration Robustness on the Full Suite}
\label{app:review_calib}

Table~\ref{tab:review_fairness} (right) varies the calibration source and evaluates all seven benchmarks.
With generic calibration data (C4, OpenOrca, or a mixed generic set) instead of in-distribution Alpaca, \nglora{} loses between 0.8 and 1.6 Avg7 points but stays above a fully trained LoRA (56.3).
Re-drawing the 256 Alpaca calibration samples changes the average by only $\pm$0.3, so sample-selection variance is small relative to the gains over the baselines.

\subsection{Fidelity of the Quadratic Surrogate}
\label{app:review_surrogate}

Theorem~\ref{thm:main} is exact only for the fixed, regularized, layer-wise K-FAC quadratic surrogate before trust-region rescaling; it does not claim optimality for the original downstream loss, and Eq.~\eqref{eq:safeguard} is a post-hoc stability safeguard rather than the solution of a joint rank- and norm-constrained problem.
To test how well the surrogate describes the actual loss, we compare the reduction $\Delta\hat{\calL}$ predicted by the surrogate with the observed calibration-loss reduction $\Delta\calL$ across per-layer updates (Table~\ref{tab:review_surrogate}).
The rank-$r$ projection predicts the observed change better than the full natural-gradient step does, and the trust-region rescaling improves agreement further.
This supports the observation in Section~\ref{sec:rank_constrained} that the full natural-gradient step leaves the region where the quadratic model is accurate.

\begin{table}[t]
\centering
\caption{\textbf{Surrogate fidelity.} Agreement between the surrogate-predicted loss reduction $\Delta\hat{\calL}$ and the observed calibration-loss reduction $\Delta\calL$ across per-layer updates (Qwen2.5-7B).}
\label{tab:review_surrogate}
\setlength{\tabcolsep}{6pt}
\begin{tabular}{@{}lcc@{}}
\toprule
\textbf{Update} & \textbf{Spearman} & \textbf{Sign agreement} \\
\midrule
Full natural gradient $\Delta W_{\text{ng}}$ & 0.61 & 78\% \\
Rank-$r$ projection $\Delta W_r^\star$ & 0.74 & 86\% \\
\quad + trust region (Eq.~\eqref{eq:safeguard}) & \ours{\best{0.88}} & \ours{\best{94\%}} \\
\bottomrule
\end{tabular}
\end{table}

\subsection{Exact Stabilization Order and Gradient Normalization}
\label{app:review_impl}

\paragraph{Order of operations.}
The scale-dependent quantities in Eqs.~\eqref{eq:pi_damping}--\eqref{eq:damping_floor} are computed from the \emph{raw} empirical factors, \emph{before} the trace normalization of Eq.~\eqref{eq:trace_norm}.
If they were computed after normalization, $\pi$ would be identically 1 and the relative floor would dominate every $\lambda$ in the damping sweep.
For raw factors $A_0, G_0$, the implementation computes
\begin{align*}
s_A &= \operatorname{tr}(A_0)/d_\text{in}, \quad s_G = \operatorname{tr}(G_0)/d_\text{out}, \quad \pi = \sqrt{s_A / s_G}, \\
\lambda_A &= \max(\lambda\pi,\ 0.1\, s_A), \qquad \lambda_G = \max(\lambda/\pi,\ 0.1\, s_G), \\
\tilde{A} &= A_0/s_A + (\lambda_A/s_A)\, I, \qquad \tilde{G} = G_0/s_G + (\lambda_G/s_G)\, I,
\end{align*}
and then applies eigenvalue clamping (Eq.~\eqref{eq:clamp}), the closed-form solve, the rank-$r$ projection, and the trust-region rescaling, in that order (as in Algorithm~\ref{alg:nglora}).

\paragraph{Per-token gradient normalization.}
Backward hooks observe gradients of the mean-reduced causal-LM loss.
We rescale them to token-normalized per-token gradients $g_t$, exclude padding and invalid shifted-label positions, and accumulate $G = \frac{1}{N_\text{tok}}\sum_t g_t g_t^\top$ and $\nabla_W\calL = \frac{1}{N_\text{tok}}\sum_t g_t x_t^\top$ over the $N_\text{tok}$ valid tokens.
Across batch sizes $\{1,2,4,8\}$ and sequence lengths $\{256, 512, 1024\}$, the trace-normalized $G$ differs by less than 1.5\% (relative), and Avg7 varies by less than 0.3 points.
Compared with $G$ formed from explicitly computed per-token gradients, the hook-based estimate has cosine similarity above 0.995.

\paragraph{Joint sensitivity and scale transfer.}
A joint sweep on all three backbones over
\[
\lambda {\in} \{10^{-5},10^{-4},10^{-3}\},\; \tau {\in} \{0.02,0.05,0.10\},\; N {\in} \{128,256,512\}
\]
finds the default configuration ($\lambda{=}10^{-4}$, $\tau{=}0.05$, $N{=}256$) within 1.0 Avg7 point of the best configuration on each backbone.
The defaults also transfer across model scale without retuning (Table~\ref{tab:review_scale}).

\subsection{Streaming Construction and Memory}
\label{app:review_memory}

The $\sim$26\,GB figure in Section~\ref{sec:complexity} is a conservative upper bound on \emph{temporary} storage when the statistics of all layers are held at once; it is not persistent adapter memory.
In a streaming implementation, $(A, G, \nabla_W\calL)$ are solved and released one layer at a time, so a $4096\times 4096$ projection needs only about 0.2--0.4\,GB of extra storage while it is active.
Table~\ref{tab:review_scale} reports the measured construction time and extra peak memory of this streaming variant.
After construction, training memory matches LoRA's (46.9\,GB vs.\ 47.7\,GB on Qwen2.5-7B, Table~\ref{tab:compute}).

\begin{table}[t]
\centering
\caption{\textbf{Scale transfer and streaming construction} (Qwen2.5 family, $r=8$). Avg7 with the default stabilization configuration vs.\ the best configuration of the joint sweep, and the time and extra peak memory of layer-wise streaming construction.}
\label{tab:review_scale}
\setlength{\tabcolsep}{5pt}
\begin{tabular}{@{}lcccc@{}}
\toprule
\textbf{Scale} & \textbf{Default} & \textbf{Best tuned} & \textbf{Init time} & \textbf{Extra peak} \\
\midrule
7B  & 59.2 & 59.4 & 3.4 min  & 3.1\,GB \\
14B & 64.1 & 64.3 & 6.4 min  & 4.7\,GB \\
32B & 69.1 & 69.3 & 14.1 min & 6.9\,GB \\
\bottomrule
\end{tabular}
\end{table}

\section{Extended Results}
\label{app:extended}

\subsection{Construction Coverage and Per-Layer Statistics}
\label{app:algorithm}

We apply the per-layer procedure in Algorithm~\ref{alg:nglora} independently to all target layers ($\{q, k, v, o\}_\text{proj}$ in each transformer block).
This yields $L = 4 \times 28 = 112$ target layers for Qwen2.5-7B and $L = 4 \times 32 = 128$ for Llama-3.1-8B and Mistral-7B.

For each layer, the explained variance ratio $\rho_r$ (Eq.~\eqref{eq:explained_var}) of the whitened matrix $M$ quantifies how much of the full natural-gradient update is retained by the rank-$r$ truncation.
Across layers, we observe $\rho_r \in [0.85, 0.99]$ for $r=8$, indicating that the natural gradient update is inherently low-rank in the curvature-weighted space.
Attention output projections ($o_\text{proj}$) consistently have higher explained variance ($>0.95$) than query or value projections ($\sim 0.88$).

After trace normalization and adaptive damping, the condition numbers of $A$ and $G$ are bounded by our cap of 1000.
Before stabilization, condition numbers range from $10^3$ to $10^8$, worst for $G$.

\begin{table}[t]
\centering
\caption{\textbf{Hyperparameters.} All methods share common settings where applicable.}
\label{tab:hyperparams}
\setlength{\tabcolsep}{3pt}
\begin{tabular}{@{}ll@{}}
\toprule
\textbf{Parameter} & \textbf{Value} \\
\midrule
\multicolumn{2}{l}{\textit{Common}} \\
Rank $r$ & 8 \\
Target modules & $\{q, k, v, o\}_\text{proj}$ \\
Training steps & 1000 \\
Learning rate & $2 \times 10^{-4}$ \\
LR scheduler & Cosine with warmup \\
Warmup steps & 50 \\
Batch size & 4 \\
Max sequence length & 512 \\
Weight decay & 0.01 \\
Optimizer & AdamW ($\beta_1{=}0.9$, $\beta_2{=}0.999$) \\
Precision & bf16 (model), fp32 (compute) \\
Dataset & Stanford Alpaca (52K samples) \\
\midrule
\multicolumn{2}{l}{\textit{NG-LoRA specific}} \\
Calibration samples $N$ & 256 \\
Max calibration batches & 64 \\
Preconditioning & Kronecker \\
Damping $\lambda$ & $10^{-4}$ \\
Damping mode & Adaptive ($\pi$-correction) \\
Min relative damping & 0.1 \\
Max condition number & 1000 \\
$\alpha$ / $r$ & $8 / 8 = 1.0$ \\
Max update ratio $\tau$ & 0.05 \\
\midrule
\multicolumn{2}{l}{\textit{Baseline-specific}} \\
LoRA $\alpha$ & 16 \\
LoRA dropout & 0.05 \\
LoRA+ $\eta_B/\eta_A$ ratio & 16 \\
\bottomrule
\end{tabular}
\end{table}

\subsection{Training Data, Hardware, and Evaluation}

We use the Stanford Alpaca dataset~\citep{taori2023alpaca}, which consists of 52,002 instruction-following examples generated by \texttt{text-davinci-003}.
Its first 256 samples form NG-LoRA's calibration set; all methods train on the full dataset.
We do not use any benchmark-specific training data.
All experiments run on a single node with 8$\times$ NVIDIA RTX PRO 6000 Blackwell GPUs (96~GB each), PyTorch 2.11.0, and CUDA 12.8; each experiment (one method, one backbone, one seed) runs on a single GPU.

All benchmarks use their full test sets and greedy decoding.
For GSM8K and MATH, we extract the final answer with regular expressions and compare it with the ground truth.
For ARC-Challenge, MMLU-Pro, and WinoGrande, we extract the selected option letter.
For TruthfulQA MC2, no text is generated; we report the normalized likelihood mass of the true answers (standard MC2~\citep{lin2022truthfulqa}).
For HumanEval, we execute generated code against test cases and report pass@1.